\documentclass[11pt]{article}

\usepackage[preprint]{acl}

\usepackage{times}
\usepackage{latexsym}
\usepackage{pgfplots}
\usepackage{amsmath}

\usepgfplotslibrary{groupplots}
\pgfplotsset{compat=1.18}

\usepackage[T1]{fontenc}

\usepackage[utf8]{inputenc}

\usepackage{microtype}

\usepackage{inconsolata}

\usepackage{graphicx}

\title{Effect of Class Order on Overlapping Entity Types in Zero-shot NER}

\author{Jihun Choi \qquad Taishi Yamaoka \\
  Knowledge Work Inc. \\
  Tokyo, Japan \\
  \texttt{jihun.choi@knowledgework.com}
}

\begin{document}
\maketitle
\begin{abstract}
Zero-shot named entity recognition (NER) models typically receive all entity classes in one input, in which they should appear in some order in input.
However, the effect of class order has rarely been measured.
We evaluate 9 models, both generation-based and span scoring, on the same eight class orders over the five domains of CrossNER.
Results show that the best and worst orders differ by up to 10.3 F1, and the label changes are concentrated in overlapping pairs such as \texttt{Person} and \texttt{Politician}: take up 3--11\% of a domain's class pairs, but at least 78\% of the label changes in Politics for every model.
Exchanging only the two classes of an overlapping pair changes how often the specific class is labeled as the general one, by up to 88 percentage points.
Though these overlapping pairs exhibit high influence on model behavior, the direction differs between models and between positions of the pair.
No countermeasure we test removes the effect: methods that reduce order dependence weaken it at a cost in accuracy, and prompt modifications that address the pair lower the confusion but not its dependence on the order.
\end{abstract}

\section{Introduction}
\label{sec:intro}

Named entity recognition (NER) is a well-established and important task in natural language processing (NLP), whose goal is to find out named entities in a text and classify them into labels such as people, organization, location, etc.
For a long time, NER has been addressed by training a model using training data built upon a specific annotation scheme. However, that line of approach does not guarantee generalization over different domains and class label spaces.

Zero-shot NER tackles this problem of generalization, typically by specifying available classes at inference time~\cite{aly-etal-2021-leveraging}.
Along with advancements in pretrained language models (PLMs) and large language models (LLMs), the schema information is usually provided as input to the models in the form of a text sequence, i.e. prompting~\cite{sainz2024gollie,zhou2024universalner,zaratiana-etal-2024-gliner}.
Since the set of available classes is given as text, they should be written in some order, and that choice is left to the user: the same set of classes can be represented in many orders.

The order of candidate labels is known to affect LLM-based text classification and multiple-choice question answering~\cite{wang-etal-2023-primacy,pezeshkpour-hruschka-2024-large,zheng2024large}.
Class order is treated as a concern in zero-shot NER as well; several models shuffle classes during training~\cite{sainz2024gollie,ding-etal-2024-rethinking,zaratiana-etal-2024-gliner}, while guidance on the order itself is limited to brief remarks that a specific class should precede the general class that contains it, in NER~\cite{nandi-agrawal-2024-improving} and in LLM-based content classification~\cite{willner2024policy}.
There exists little work on measurements of the effect; the spread of model scores over three orders~\cite{kumaresan2026redefiner}, and the order of entity types in few-shot NER~\cite{lee-etal-2022-good}.
To the best of our knowledge, no prior work tests whether the guideline holds or studies to which class labels a change of order affects.

In this work, we evaluate zero-shot NER models of two kinds, namely generation-based and span scoring models, on the same eight class orders: the original order, its reverse, and six random orders.
The evaluation covers the five domains of CrossNER~\cite{liu2021crossner} and a subset of Few-NERD~\cite{ding-etal-2021-nerd}.
Further, to isolate the effect of a single pair of classes, we also conduct evaluation under whose setup only two of the entire classes are swapped and the rest are unchanged.
We apply this class swapping setup to \textit{overlapping pairs} such as \texttt{Person} and \texttt{Politician}; or \texttt{Organization} and \texttt{Company}.
We then test whether methods that target order dependence, or prompt rules that target the pair, remove the effect.

Our main finding is that the order of an overlapping pair changes the labels in every model we test, but not in a shared direction.
Putting the general class first makes Qwen3-8B~\cite{qwen3technicalreport} and GLiNER2.5-base~\cite{zaratiana2025gliner2efficientmultitaskinformation} classify more mentions of the specific class as the general class by 14 to 30 percentage points, and makes GoLLIE-7B fewer by 6 to 14 percentage points.
This indicates that, contrary to practical suggestions on class order, an order that helps one model can harm another, and no single ordering of the pair is preferable across models.
The effect is large: on CrossNER, the best and the worst of the eight orders differ by 5.6 to 10.3 in F1 in four of the models, while making span detection ability nearly unchanged.
For GoLLIE-7B, GuideX-8B, and GLiNER2.5-base, these gaps shrink to 0.9 to 2.1 points when the class is ignored, which indicates that the order changes the labels and not the spans the models find.
It is also particular to overlapping pairs; in most cases, swapping such pair changes the labels more than swapping two non-overlapping classes does in CrossNER, and the same pattern appears on Few-NERD.
Finally, the effect is not removed by methods that address order dependence, nor by prompt rules for the pair.

Our contributions are as follows.
Firstly, we compare the effect of class order at inference across zero-shot NER models of different architectures, using the same eight class orders for every model.
Secondly, to the best of our knowledge, this is the first work that decomposes the order effect by class pair, using a controlled swap of two classes.
Thirdly, we evaluate whether the effect is removed by existing methods that address order dependence or by prompts that directly address overlapping pairs.

\section{Related Work}
\label{sec:relwork}

\paragraph{Zero-shot NER.}
Zero-shot NER models recognize entity classes not seen in training.
One line of work gives the sentence with the description of a single class, and queries one class at a time~\cite{aly-etal-2021-leveraging,zhou2024universalner}, therefore have no class order.
Most recent models instead receive all classes in one input, where determining the order is left to the user. These include generative models encoding class definitions as code~\cite{sainz2024gollie,li-etal-2024-knowcoder,fuente-etal-2025-guidex} or a list of labels~\cite{wang2023instructuiemultitaskinstructiontuning,ding-etal-2024-rethinking,yang-etal-2025-beyond}, and encoder-only models concatenating the class names with the sentence and score every span against each class~\cite{zaratiana-etal-2024-gliner,zaratiana2025gliner2efficientmultitaskinformation}.
Several of those models shuffle classes during training to reduce dependence on the order~\cite{sainz2024gollie,ding-etal-2024-rethinking,yang-etal-2025-beyond,zaratiana-etal-2024-gliner}, but none of them measures how the output changes when the class order is varied at inference.

\paragraph{Order sensitivity.}
Language models are sensitive to the order of parts of a prompt even when these parts are interchangeable, including few-shot examples~\cite{zhao2021calibrateuseimprovingfewshot,lu-etal-2022-fantastically}, answer options in multiple-choice question answering~\cite{pezeshkpour-hruschka-2024-large,zheng2024large}, and candidate labels in text classification~\cite{wang-etal-2023-primacy,he2026bettercodebooksenoughpredictive}.
In causal language models, this sensitivity has been attributed to the attention mask and positional encoding~\cite{mcilroyyoung2024orderindependencefinetuning,wang2025eliminating}, and in multiple-choice questions the model's uncertainty between its top options~\cite{pezeshkpour-hruschka-2024-large}.
For NER, prior work is limited.
The order of entity types is studied for demonstrations of few-shot NER~\cite{lee-etal-2022-good}, and in concurrent work \citet{kumaresan2026redefiner} evaluate one zero-shot NER model under three class orders.
All of those studies quantify the effect of class order as a whole, through a change in the overall score or changes in prediction.
In contrast, we identify the classes it acts on, by exchanging two classes and keeping every other class in its place.

\paragraph{Reducing order dependence.}
There exist two lines of work for mitigating this sensitivity without retraining the model.
The first aims to the generation output invariant to the order, by restricting attention between input parts~\cite{mcilroyyoung2024orderindependencefinetuning} or by reassigning positions~\cite{wang2025eliminating,yoon-etal-2025-rotor}.
The second aggregates predictions over multiple orders, via consensus ranking~\cite{tang-etal-2024-found} or majority vote~\cite{lin-etal-2025-gems}.
To the best of our knowledge, none of these has been applied to the list of classes of an NER model, where classes can overlap and the output is a set of labeled spans.
Since invariance means the same output for every order, not necessarily a correct output, we examine whether the confusion within overlapping pairs persists under these methods.

\paragraph{Overlapping classes.}
In NER, entity classes in a schema are often not mutually exclusive, e.g. \texttt{Person} and \texttt{Politician}.
Both supervised~\cite{liu2021crossner} and zero-shot models~\cite{sainz2024gollie,ewais-etal-2026-just} are known to confuse such overlapping classes.
As treatments for this problem, it is proposed to write the overlapping relation in the schema, such as inheritance~\cite{li-etal-2024-knowcoder}, renaming the general class~\cite{yang-etal-2025-beyond,glocker-kuhlmann-2026-meld}, the precedence rule~\cite{kumaresan2026redefiner}, or listing the specific class first~\cite{nandi-agrawal-2024-improving}.
We show that the label of a mention depends on which class of an overlapping pair comes first, and we test whether each treatment reduces this dependence.

\section{Experiment Setup}
\label{sec:setup}

\subsection{Task definition}
In zero-shot NER, a model receives a sentence $x = (w_1, \ldots, w_m)$ of $m$ words and a list of $n$ entity classes $C=(c_1, \ldots, c_n)$, where $c_k \in C$ indicates the $k$-th class name (and class definition for some models).
A \textit{span} is a contiguous word sequence $w_{i:j}=(w_i, \ldots, w_j)$ where $1 \le i \le j \le m$.
The model returns a set of triples $(i, j, c)$, each assigning the class $c \in C$ to the span $w_{i:j}$, and $c$ is not required to appear in training data.
A \textit{class order} is a permutation $\pi(C)$ of $C$; changing it moves the classes in the input and leaves everything else unchanged.
In NER, there exists no intended order, so an ideal model would return the same output for every $\pi$.

We call a class pair $(c_g, c_s)$ for $c_g, c_s \in C$ an \textit{overlapping pair} when every entity that belongs to $c_s$ also belongs to $c_g$, for example $c_g=\texttt{Person}$ and $c_s=\texttt{Politician}$.
In practice, however, datasets assign a single class to each mention, so that a mention $w_{i:j}$ labeled with $c_s$ does not have the label $c_g$.
Therefore, a model that outputs $(i, j, c_g)$ instead of $(i, j, c_s)$ is scored as wrong in automatic evaluation.

\subsection{Models}
We study 9 zero-shot NER models, which fall into two groups by how they produce outputs. Table~\ref{tab:model-comparison} summarizes the models studied in this work.

The first group of models generates the annotation as text.
GoLLIE-7B~\cite{sainz2024gollie} and GuideX-8B~\cite{fuente-etal-2025-guidex} are models trained for information extraction and read the classes as Python class definitions with guidelines (as comments).
We give the same prompts as GoLLIE-7B to GuideX-8B.
Qwen3-8B~\cite{qwen3technicalreport} is a general-purpose instruction-tuned LLM, and we prompt it with the list of classes and their definitions in a plain text.

The second group of models does not generate text but scores every candidate span against each class.
GLiNER~\cite{zaratiana-etal-2024-gliner}, GLiNER2, GLiNER2.5~\cite{zaratiana2025gliner2efficientmultitaskinformation}, and NuNER Zero-span~\cite{bogdanov2024nuner} encode the class names with the sentence using a bidirectional encoder, while ReDefiNER~\cite{kumaresan2026redefiner} builds on a causal language model and reads a rulebook with one section per class to construct an input.
All prompts used in experiments are summarized in Figure~\ref{app:fig:prompts} in Appendix~\ref{app:sec:experimental-details}.

\begin{table*}[t]
\centering
\small
\begin{tabular}{lll}
\hline
Model & Backbone & Representation of classes \\
\hline
\multicolumn{3}{l}{\textit{Generation-based models}} \\
GoLLIE-7B & CodeLlama-7B & Python class definitions with guidelines \\
GuideX-8B & Llama-3.1-8B & Python class definitions with guidelines \\
Qwen3-8B & Qwen3-8B & Plain-text definitions \\
\hline
\multicolumn{3}{l}{\textit{Span scoring models}} \\
GLiNER-large-v2.1 & DeBERTa-v3-large & Class names \\
GLiNER2-base & DeBERTa-v3-base & Class names optionally with guidelines \\
GLiNER2-large & DeBERTa-v3-large & Class names optionally with guidelines \\
GLiNER2.5-base & DeBERTa-v3-base & Class names optionally with guidelines \\
NuNER Zero-span & DeBERTa-v3-large & Class names \\
ReDefiNER & Qwen3.5-0.8B & One rulebook section per class \\
\hline
\end{tabular}
\caption{Comparison of models studied.}
\label{tab:model-comparison}
\end{table*}

\subsection{Class orders}
For each dataset, we used 8 fixed class orders: the original order, its reverse, and 6 random permutations drawn with a fixed seed, so all models receive the same eight orders.

For CrossNER~\cite{liu2021crossner}, the original order is the one appearing in the prompts that GoLLIE~\cite{sainz2024gollie} uses.
For Few-NERD~\cite{ding-etal-2021-nerd}, it is the order appearing in the paper, where each general class follows its specific classes.

The reverse order is included because it inverts the relative order of every pair at once, which is especially useful in Few-NERD since the original order of it lists classes from general to specific, which are inverted in the reverse order.

\subsection{Evaluation metrics}
For evaluation, micro-averaged F1 over mentions is used, where a mention is assumed to be correct if both of its predicted span and class match the reference annotation.
We define \textit{order gap} as the difference between its highest and lowest F1 over the 8 orders.

To find out the source of score differences, F1 is recomputed over two relaxed conditions.
In the first condition, the class label is ignored and a mention is assumed to be correct if the predicted span boundary matches. If a gap disappears in this condition, it would indicate that the labeling part is the culprit, not span detection part.
In the second condition, two classes of an overlapping pair are treated equally. Scores from this condition would test whether a gap is from a models' behavior of being confused between two overlapping classes.

\subsection{Inference details}
To make outputs deterministic, generation-based models decode greedily, which differs from the default settings of GuideX-8B and Qwen3-8B, and for Qwen3-8B the thinking mode is turned off.
If a generated output cannot be parsed (e.g. malformed output, length limit exceed, hallucinated class names), it is treated as yielding no prediction for the sentence.
Such outputs were under 1\% for GoLLIE-7B and GuideX-8B, and 2.6--6.3\% per domain for Qwen3-8B (Table~\ref{app:tab:failed} in Appendix~\ref{app:sec:experimental-details}).
For span scoring models, we keep every span having class score larger than a threshold of $0.5$.

\section{Order Effects}
\subsection{Order gaps}
\label{ssec:order-gaps}

Table~\ref{tab:order-gaps} summarizes the order gap of each model on each CrossNER domain.
Four models show large gaps: GLiNER2.5-base, GoLLIE-7B, and Qwen3-8B in four domains ($9.27$--$10.30$, $5.63$--$8.97$, $5.60$--$7.91$ F1), and GuideX-8B in Music and Politics ($6.73$--$6.89$).
ReDefiNER exhibits moderate gaps, from $2.19$ to $4.24$ points, and the gaps of the remaining four models are at most $1.9$ points when they read class names only.
The highest and lowest F1 of each model, and the intervals obtained from pairwise bootstrap are available in Appendix~\ref{app:ssec:crossner}.

Results show the trickiness of order gaps: neither the model type nor its training or fine-tuning show sustained patterns about which models are sensitive.
Both the generative and the span scoring group contain models with large gaps, and GLiNER2.5-base and GLiNER2-base have encoders of the same size and read the same input, yet their gaps in Literature largely differ.
GoLLIE-7B was trained with the classes in shuffled order and still shows gaps of up to $9$ points.
With guidelines added to the class names, the gaps of GLiNER2.5-base fall by about half.
The gap of GLiNER2-base in AI instead rises from $0.9$ to $8.7$ points; this gap does not involve the \texttt{Person} pair, but comes from the two orders that list \texttt{Field} first.

When the class is ignored, the large gaps of GoLLIE-7B, GuideX-8B, and GLiNER2.5-base fall to $0.85$--$2.14$ points, so the order changes their labels rather than the spans they find, while $2.13$--$4.54$ points remain for Qwen3-8B arguably due to the fact it is not trained for NER (Table~\ref{app:tab:class-ignored} in Appendix~\ref{app:sec:gaps}).

The thing that also worth nothing is that, the labels that change under class order are not spread evenly over the classes.
A large part of these gaps lies in a single overlapping pair.
When \texttt{Person} and the specific class of the domain are merged into one class, the gap of GoLLIE-7B falls from $8.97$ to $2.02$ points in Music, and that of GLiNER2.5-base from $10.30$ to $1.95$ in Literature.

The overlapping pair shows the effect more directly (Table~\ref{tab:pairrange}).
Over the 8 orders, the percentage of specific mentions that GLiNER2.5-base labels \texttt{Person} ranges from 2\% to 77\% in Science, and that of GoLLIE-7B from 8\% to 76\% in Music.
Even for the models with small gaps the range is narrow, the confusion is either frequent or rare: GLiNER2-base labels 61\% to 73\% of researchers \texttt{Person} in every order, whereas NuNER Zero-span 6\% to 9\% of musical artists.

We also run Qwen3-8B, which reads free-text instructions, on seven paraphrased instructions with the classes in the original order.
Paraphrasing changes F1 about as much as reordering does: the gap over wordings is $2.8$ to $7.8$ points, against $3.9$ to $7.9$ over orders.
However, the two differ in what they change.
Over the different instructions, the percentage of specific mentions labeled \texttt{Person} stays within $3$ to $11$ points in every domain, while over the different orders it moves by $23$ to $43$ points in 4 of 5.
This indicates that, for the model class order acts a critical role in deciding into which of the two classes in a overlapping pair the model will predict.
Full results are available in Appendix~\ref{app:ssec:paraphrasing}.

\begin{table*}[t]
\centering
\small
\renewcommand{\arraystretch}{1.15}
\begin{tabular}{l rr rr rr rr rr}
\hline
 & \multicolumn{2}{c}{AI} & \multicolumn{2}{c}{Literature} & \multicolumn{2}{c}{Music} & \multicolumn{2}{c}{Politics} & \multicolumn{2}{c}{Science} \\
\cline{2-11}
Model & Gap & Merged & Gap & Merged & Gap & Merged & Gap & Merged & Gap & Merged \\
\hline
GoLLIE-7B & 3.63 & 4.30 & \textbf{5.63} & 1.21 & \textbf{8.97} & 2.02 & \textbf{6.43} & 3.27 & \textbf{7.60} & 3.54 \\
GuideX-8B & 3.67 & 1.80 & 1.64 & 2.23 & \textbf{6.89} & 4.88 & \textbf{6.73} & 4.83 & 3.90 & 1.92 \\
Qwen3-8B & 3.90 & 4.35 & \textbf{6.25} & 2.45 & \textbf{7.91} & 4.72 & \textbf{5.60} & 4.60 & \textbf{7.50} & 4.61 \\
\hline
GLiNER-large-v2.1 & 0.85 & 0.99 & 1.35 & 0.51 & 1.10 & 0.60 & 1.25 & 1.31 & 1.10 & 1.33 \\
GLiNER2-base & 0.89 & 0.80 & 0.92 & 0.80 & 1.01 & 0.77 & 1.15 & 0.71 & 1.19 & 0.67 \\
\quad + guidelines & \textbf{8.69} & \textbf{8.78} & 0.37 & 0.65 & 0.93 & 0.93 & 0.76 & 0.62 & 3.23 & 1.14 \\
GLiNER2-large & 0.79 & 0.82 & 1.84 & 0.95 & 1.08 & 1.06 & 0.73 & 0.66 & 1.49 & 1.11 \\
\quad + guidelines & 1.82 & 1.40 & 2.89 & 2.61 & 2.79 & 2.86 & 1.49 & 1.51 & 1.49 & 1.76 \\
GLiNER2.5-base & 4.06 & 2.98 & \textbf{10.30} & 1.95 & \textbf{9.52} & 3.37 & \textbf{9.27} & \textbf{5.77} & \textbf{9.33} & 2.51 \\
\quad + guidelines & 1.25 & 1.43 & 4.29 & 1.29 & 4.27 & 2.58 & 2.86 & 4.21 & \textbf{5.87} & 3.08 \\
NuNER Zero-span & 1.36 & 1.02 & 1.50 & 0.74 & 0.85 & 0.74 & 1.28 & 1.33 & 1.50 & 0.70 \\
ReDefiNER & 2.55 & 2.92 & 3.16 & 1.32 & 2.39 & 1.48 & 2.19 & 1.45 & 4.24 & 1.41 \\
\hline
\end{tabular}
\caption{Order gap in F1 on CrossNER (Gap), and the gap when \texttt{Person} and the domain's specific class are scored as one class (Merged). Bold marks values of 5 points or more.}
\label{tab:order-gaps}
\end{table*}

\begin{table}[t]
\centering
\small
\renewcommand{\arraystretch}{1.15}
\setlength{\tabcolsep}{5pt}
\begin{tabular}{lrrrrr}
\hline
Model & AI & Lit. & Music & Pol. & Sci. \\
\hline
GoLLIE-7B & 42.5 & 25.4 & 68.7 & 45.2 & 33.8 \\
GuideX-8B & 31.9 & 10.9 & 32.6 & 28.2 & 25.3 \\
Qwen3-8B & 9.4 & 27.0 & 42.5 & 24.7 & 22.9 \\
\hline
GLiNER-large-v2.1 & 10.0 & 6.3 & 4.5 & 4.9 & 9.8 \\
GLiNER2-base & 11.9 & 1.8 & 5.8 & 6.6 & 7.6 \\
GLiNER2-large & 7.5 & 7.4 & 1.7 & 3.3 & 14.0 \\
GLiNER2.5-base & 61.3 & 44.4 & 59.8 & 57.5 & 74.3 \\
NuNER Zero-span & 9.4 & 6.7 & 3.1 & 5.8 & 6.2 \\
ReDefiNER & 12.5 & 10.9 & 9.5 & 15.7 & 27.6 \\
\hline
\end{tabular}
\caption{Difference in percentage points of specific mentions labeled \texttt{Person}, between the highest and the lowest value over the eight orders.}
\label{tab:pairrange}
\end{table}

\subsection{Label changes}
\label{ssec:label-changes}

To see which labels the order changes, we compare the predictions of each of the $\binom{8}{2} = 28$ pairs from 8 orders and count the number of label changes when both predict a mention with a single class and the two classes differ (Table~\ref{tab:label-changes}).

The changes are concentrated in overlapping pairs: these are about 3\% of the class pairs of a domain (11\% in Politics), but they occupy at least 78\% of the label changes of every model in Politics.
In other domains they hold 48\% to 78\% for GoLLIE-7B and GLiNER2.5-base, and 17\% to 59\% for GuideX-8B, Qwen3-8B and ReDefiNER.
Full details on label changes are available in Appendix~\ref{app:sec:label-changes}.

\begin{table}[t]
\centering
\footnotesize
\setlength{\tabcolsep}{3pt}
\begin{tabular}{l r rrrrr}
\hline
 & & \multicolumn{5}{c}{In overlapping pairs (\%)} \\
\cline{3-7}
Model & Changes & AI & Lit. & Music & Pol. & Sci. \\
\hline
GoLLIE-7B & 26,824 & 50.1 & 64.9 & 70.0 & 82.8 & 67.4 \\
GuideX-8B & 21,860 & 37.5 & 51.3 & 43.3 & 91.5 & 59.1 \\
Qwen3-8B & 34,093 & 17.5 & 51.6 & 46.5 & 85.2 & 45.8 \\
\hline
GLiNER-large-v2.1 & 6,923 & 38.5 & 61.0 & 52.5 & 95.1 & 62.1 \\
GLiNER2-base & 1,246 & 9.8 & 26.0 & 24.3 & 84.7 & 19.2 \\
GLiNER2-large & 3,009 & 2.9 & 54.9 & 12.4 & 78.4 & 27.6 \\
GLiNER2.5-base & 22,384 & 47.6 & 75.3 & 67.9 & 94.7 & 78.0 \\
NuNER Zero-span & 4,784 & 48.9 & 64.6 & 49.4 & 91.9 & 85.0 \\
ReDefiNER & 19,193 & 23.5 & 44.6 & 36.8 & 80.7 & 51.6 \\
\hline
\end{tabular}
\caption{
Label changes over the 28 pairs of 8 class orders.
Overlapping pairs occupy 3.3\%, 3.0\%, 2.6\%, 11.1\%, and 2.9\% of the all class pairs of the five domains respectively.
}
\label{tab:label-changes}
\end{table}

\subsection{Controlled swap}
\label{ssec:controlled-swap}
Now, instead of changing the positions of all classes at once, here we limit the order change to a specific overlapping pair $(c_g, c_s)$.
We keep the remaining classes in their original order and insert the pair at a placement $p = (a, b)$ where $1 \le a < b \le n$ where $n$ is the number of classes.
We use four placements, $P = \{(1, 2),\allowbreak\ (\lfloor n/2 \rfloor, \lfloor n/2 \rfloor + 1), \allowbreak\ (n-1, n), \allowbreak\ (1, n) \}$: the two classes next to each other at the start, in the middle, or at the end of the list, or at two ends.
For each $p \in P$, let $\pi_p$ be the order with $c_g$ in slot $a$ and $c_s$ in slot $b$, and let $\tilde{\pi}_p$ be the order with the two exchanged; $\pi_p$ and $\tilde{\pi}_p$ differ only in which of $c_g$ and $c_s$ comes first.

For the test set $D$, let $\hat{Y}_\pi(x)$ be the set of triples $(i, j, c)$ that the model returns for a sentence $x \in D$ under the class order $\pi$, and $M_s$ be the set of gold mentions $(x, i, j)$ of $c_s$ in $D$.
Let $M_{s \to g}(\pi) \subseteq M_s$ be the mentions for which $\hat{Y}_\pi(x)$ contains $(i, j, c_g)$ and not $(i, j, c_s)$.
The \textit{confusion rate} $\rho$ of the pair under $\pi$ is defined by: 
\begin{equation*}
  \rho(\pi) = \frac{|M_{s \to g}(\pi)|}{|M_s|}.
\end{equation*}
Then, the \textit{swap effect} of the placement $p$ is the difference of the two rates: 
\begin{equation*}
  \Delta_p = \rho(\pi_p) - \rho(\tilde{\pi}_p),
\end{equation*}
which we report in percentage points together with its mean $\bar{\Delta} = \frac{1}{4}\sum_{p \in P} \Delta_p$ over the four placements.
A positive value means that placing the specific class first reduces the confusion, and a negative value indicates it increases it.

We use Politics and Science domains of CrossNER on GoLLIE-7B, GuideX-8B, Qwen3-8B, GLiNER2.5-base, and ReDefiNER models, taking \texttt{Person} as $c_g$ and \texttt{Politician} or \texttt{Scientist} as $c_s$.
Appendix~\ref{app:sec:swap} presents all results, including the other CrossNER domains and Few-NERD.

The result shows that the order of the pair changes the confusion rate in every model, but not in the same direction.
$\bar{\Delta}$ is positive for Qwen3-8B ($14.7$ and $14.2$ points in Politics and Science), GLiNER2.5-base ($23.2$ and $30.2$) and GuideX-8B ($4.2$ and $4.6$), and negative for GoLLIE-7B ($-13.9$ and $-6.4$).

The placement $(1, n)$, where one class of the pair opens the list and the other closes it, shows the direction most clearly.
In that placement, the confusion rate of GLiNER2.5-base is $83$ and $88$ points higher when $c_g$ opens the list than when $c_s$ does, that of Qwen3-8B $17$ and $30$ points higher, and that of GuideX-8B $17$ and $9$ points higher; these models prefer the class that opens the list.
For GoLLIE-7B it is $39$ points lower in both domains, and for ReDefiNER $16$ and $21$ points lower; these models prefer the class that closes it.

\begin{figure*}[t]
\centering
\includegraphics[width=\textwidth]{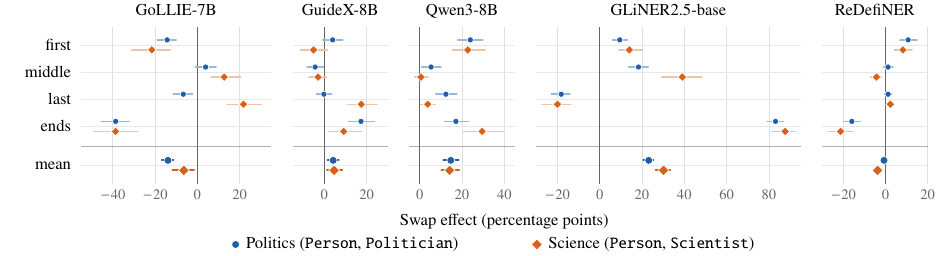}
\caption{Swap effect $\Delta_p$ at the four placements and its mean $\bar{\Delta}$, with 95\% intervals, for \texttt{Person} and the specific class in Politics and Science. GLiNER2.5-base reads class names only, and ReDefiNER is run without its rule for the pair.}
\label{fig:swap-crossner}
\end{figure*}

It is worth noting that for cases that classes in the pair are placed on adjacent positions, i.e. their relative distance is 1, the sign of $\Delta_p$ varies (`first', `middle', and `last' in Figure~\ref{fig:swap-crossner}).
For GLiNER2.5-base it is positive at $(1, 2)$ and $(\lfloor n/2 \rfloor, \lfloor n/2 \rfloor + 1)$, but negative at $(n-1, n)$.
For GoLLIE-7B in Science it is $-21$ points at $(1, 2)$ but $13$ and $22$ points in the middle and at the last.

Also on Few-NERD, which includes overlapping pairs outside the ones containing \texttt{Person}, the generation-based models show the same directions (Appendix~\ref{app:ssec:fewnerd-swap}).

\section{Countermeasures}
\label{sec:countermeasures}

We now investigate whether the effect of the pair's order can be removed at inference time, with two types of method: methods for making model less dependent on the order in general, and modifications of the prompt that tell the model how to decide between the two classes.
For each method, we report the confusion rate $\bar{\rho}$ averaged over the 8 orders of the controlled swap\footnote{Note that these are different from the 8 class orders used in \S\ref{ssec:order-gaps}.} (\S\ref{ssec:controlled-swap}), and the mean swap effect $\bar{\Delta}$ (Table~\ref{tab:countermeasures}).
Note that, a method can lower the confusion rate simply by labeling more mentions into $c_s$, regardless of the correct class.
To detect this, we also report the confusion rate in the opposite direction, namely reverse confusion rate, $\rho_{g \to s}$: the ratio of mentions whose correct label is $c_g$ that are labeled as $c_s$.

\subsection{Methods for mitigating order dependence}
Set-Based Prompting \cite{mcilroyyoung2024orderindependencefinetuning} and RoToR \cite{yoon-etal-2025-rotor} change the attention mask and the position IDs of a model, in an attempt to make segments of its input be read without a fixed order, without additional training.
We apply Set-Based Prompting and RoToR to Qwen3-8B, treating each class definition as one segment whose order is to be ignored.

Under Set-Based Prompting, the definitions cannot attend to each other, and position indices are reset for each definition, so the swap effect is then zero by design.
In exchange, F1 falls from $51.3$, the mean over the 8 class orders under ordinary attention, to $21.7$ in Politics and from $48.8$ to $23.6$ in Science, and no mention of $c_s$ is labeled correctly in either domain.

Under RoToR, every definition attends to all others, seeing them in a rotation of the single order obtained by global sorting algorithm, and the remaining text reads the definitions in that global order.
By default, RoToR uses lexicographical sorting by token IDs.
With the default lexicographical sorting, RoToR scores 3.1 and 3.8 F1 points below ordinary attention on the same order.

Other than the lexicographical one, any fixed ranking of the classes could be used; thus we additionally run RoToR using the positions used in controlled swap in \S\ref{ssec:controlled-swap} and compute $\Delta_p$.
Under this setup, $\bar{\Delta}$ is $6.5$ points in Politics and $3.2$ in Science, against $14.7$ and $14.2$ under ordinary attention.
This indicates that the dependence is reduced, but not removed: both intervals (by a pairwise bootstrap of size 2,000) excludes zero.
It does not improve the decision performance as well; mean F1 is 2.2 and 4.0 points lower than under ordinary attention and $\bar{\rho}$ does not decrease: 60.0\% against 55.2\% and 82.4\% against 78.7\%.

\subsection{Prompt modification}
We test three modifications to the prompt: (1) a precedence rule that names the pair (``Annotate a politician as Politician, not as Person''); (2) a general instruction to choose the most specific class; (3) a residual name that renames the general class (into `\texttt{other person}').
For Qwen3-8B, the additional instructions are placed after all class definitions, so their position does not change with the class order.
For ReDefiNER, we use the lines that its release adds to the rulebook sections of the two classes, for example ``Person is only for people with no political role, such as actors, singers, writers, journalists and scholars.'' in Politics.

Table~\ref{tab:countermeasures} summarizes the results.
The precedence rule, the residual name and ReDefiNER's rule lower $\bar{\rho}$ in all two domains, by $13$ to $50$ percentage points.
The general instruction about leaves it unchanged; indicating that for Qwen3-8B an additional instruction lowers the confusion only when it explicitly state the name.
However, at the same time, it shows that part of the error is moved to the other direction, as the reverse confusion rate $\bar{\rho}_{g \to s}$ rises by up to $5.3$ percentage points in ReDefiNER and $3.6$ in Qwen3-8B.

None of these edits removes the swap effect.
For Qwen3-8B, the precedence rule increases $\bar{\Delta}$ by $10.2$--$23.5$ in both domains, and the residual name increases it from $14.2$ to $27.1$ in Science. Even for configurations that decrease $\bar{\Delta}$, the amounts are within $2.5$ percentage points decrease from $14.2$--$14.7$.

ReDefiNER's rule also lowers the confusion, while at the same time its mean swap effect does not change much ($-1.3$ and $-3.0$ against $-0.7$ and $-3.7$).
While the confusion rate $\bar{\rho}$ falls in both domains, the reverse confusion rate $\bar{\rho}_{g \to s}$ is increased from $2.4\%$ and $2.0\%$ to $7.3\%$.

To summarize, the two countermeasures act on different quantities.
From the results from methods mitigating order dependence, it is shown that changing how the model reads the class list reduces the dependence on the pair's order, not the confusion itself, and costs accuracy.
The prompt modification results show that telling the model how to decide the pair reduces the confusion but leaves the dependence on its order, and in sometimes the dependency on the order can be increased.
No countermeasure we tested removes the effect of order without a loss in accuracy.

\begin{table}[t]
\centering
\scriptsize
\setlength{\tabcolsep}{2.5pt}
\begin{tabular}{l rrr rrr}
\hline
 & \multicolumn{3}{c}{Politics} & \multicolumn{3}{c}{Science} \\
\cline{2-7}\rule{0pt}{2.5ex}
Method & $\bar{\rho}$ & $\bar{\rho}_{g\to s}$ & $\bar{\Delta}$ & $\bar{\rho}$ & $\bar{\rho}_{g\to s}$ & $\bar{\Delta}$ \\
\hline
Qwen3-8B & $55.2$ & $0.3$ & $14.7$ & $78.7$ & $0.3$ & $14.2$ \\
\quad + precedence & $21.3$ & $3.9$ & $24.9$ & $42.9$ & $1.6$ & $37.7$ \\
\quad + general instruction & $56.9$ & $0.2$ & $12.7$ & $80.0$ & $0.1$ & $12.7$ \\
\quad + residual name & $14.4$ & $1.1$ & $12.2$ & $31.3$ & $1.1$ & $27.1$ \\
\quad + RoToR & $60.0$ & $0.1$ & $6.5$ & $82.4$ & $0.0$ & $3.2$ \\
\hline
ReDefiNER & $22.5$ & $2.4$ & $-0.7$ & $56.3$ & $2.0$ & $-3.7$ \\
\quad + rule added & $9.4$ & $7.3$ & $-1.3$ & $6.7$ & $7.3$ & $-3.0$ \\
\hline
\end{tabular}
\caption{Countermeasures in Politics and Science: confusion rate $\bar{\rho}$ and reverse confusion rate $\bar{\rho}_{g \to s}$ (both in \%), averaged over the 8 orders identical to the controlled swap experiments, and mean swap effect $\bar{\Delta}$ in percentage points. RoToR uses each of these 8 orders as its global order.}
\label{tab:countermeasures}
\end{table}

\section{Discussion}
\label{sec:discussion}

\paragraph{What the order acts on.}
Overlapping pairs cover 3\% to 11\% of the class pairs of a domain, yet they hold at least 78\% of the label changes in Politics for every model and 48\% to 78\% in the other domains for GoLLIE-7B and GLiNER2.5-base (\S\ref{ssec:label-changes}), and exchanging the two classes of a single pair changes the confusion rate by up to 88 points (\S\ref{ssec:controlled-swap}).
The countermeasures of \S\ref{sec:countermeasures} fit this reading from two sides.
RoToR mitigates the dependence on the class order without improving the decision: the swap effect ($\bar{\Delta})$ decreases, but the confusion rate ($\bar{\rho}$) does not.
Modifications in prompts to explicitly naming classes alter the decision towards the specific class, without making it stable: the confusion rate falls, but the swap effect remains.

\paragraph{Placing the specific class first.}
The advice to put a specific class before its general class \citep[e.g.][]{nandi-agrawal-2024-improving} assumes that the effect of the order has one direction.
Our results show that should not be taken as a general guideline.
Listing $c_s$ first reduces the confusion for GLiNER2.5-base, Qwen3-8B and GuideX-8B, but for GoLLIE-7B it raises the confusion rate, by $13.9$ and $6.4$ points on average over the four placements and by $39$ points at $(1, n)$.
The direction does not depend on the type of model; among the models that generate text and among those that score spans, the results exhibit mixed behaviors.
It does not depend on from the prompt the model uses as well; GoLLIE-7B and GuideX-8B adopt the same prompt format with the same guidelines but act in the opposite direction.
Even within a single model, it shows different behavior patterns depending on where an overlapping pair stands; ReDefiNER favors the class in the first slot when the other class appears at the adjacent position, but penalizes choosing it when the other class comes at the last.

\paragraph{On gold labels.}
CrossNER~\cite{liu2021crossner} is the dataset widely used in comparing a zero-shot NER model's transferability across various domains, and in this work we also treat it as the main dataset in analyses.
The data in it were pre-annotated from the DBpedia Ontology and then corrected by annotators, and a trace of this procedure remain in its class labels.
For example, in Politics domain, among mentions to people whose occupation fits the specific class, the gold label is \texttt{Person} for 20\% to 42\% of the mentions when the person's Wikipedia article had no infobox.
This indicates that some of what we count as reverse confusion may be a correct label.
CrossRE~\cite{bassignana-plank-2022-crossre} revised entity labels of CrossNER while annotating relations on its sentences, but of the 2,341 mentions of the pair in the test sentences it covers, 2,323 keep their class and only one moves from one class of the pair to the other.
There also remains the open question about into which of the overlapping pair a zero-shot NER should predict; CrossNER is based on DBpedia so assumes that a model should predict the specific label even in the cases that it cannot be inferred from context, while some scenarios context-dependent labeling could also be meaningful for evaluating a model's ability in deduction without prior knowledge~\cite{gillick2016contextdependentfinegrainedentitytype}, for example when one wants to apply the zero-shot NER model for domains like internal enterprise documents where background knowledge does not play a crucial role.

\section{Conclusion}
\label{sec:conclusion}

We compared the effect of class order at inference across 9 zero-shot NER models on CrossNER with the same 8 orders, and found that the labels that change depending on the order are concentrated in overlapping pairs.
Exchanging the two classes in an overlapping pair changes how often the specific class is labeled as the general one, but the direction differs between models and also between placements of the pair, so the advice to place the specific class first does not transfer.
Changing how the model reads the class list reduces this dependence at a cost in accuracy, and modifications in prompt lowers the confusion without removing the dependence.
The results from this work suggest that a list of classes has no natural order that work well across multiple configurations, even though the order changes model behavior by significantly.
For future work, we plan to investigate the optimal fine-tuning scheme and corpus for constructing a robust zero-shot NER model, along with widening the discussion beyond NER.

\section{Limitations}
Our evidence mainly comes from 5 subsets of CrossNER, in English, and in each domain from one overlapping pair that involves \texttt{Person}.
It is not thoroughly validated whether our findings hold across other datasets built with different annotation procedures or different overlapping entity types.
Due to the limit in compute resources, we test 9 openly available models of up to 8B parameters and make no claim about larger or proprietary models.
The countermeasures are tested on Qwen3-8B and ReDefiNER in two domains, with RoToR and Set-Based Prompting in our own implementations.

\bibliography{used}

\appendix

\section{Experimental Details}
\label{app:sec:experimental-details}

\subsection{Models and inputs}
\label{app:ssec:models-inputs}

Table~\ref{app:tab:checkpoints} lists the checkpoints used, and Figure~\ref{app:fig:prompts} shows
the input of each kind of model for Politics in the
original class order.
For every model, changing the class order moves the whole entry of a class, that is, its name together with its guideline and examples
where the model reads them, and changes nothing
else.

\begin{table}[!t]
\centering
\footnotesize
\setlength{\tabcolsep}{3pt}
\begin{tabular}{@{}ll@{}}
\hline
Model & Checkpoint \\
\hline
GoLLIE-7B & \texttt{HiTZ/GoLLIE-7B} \\
GuideX-8B & \texttt{HiTZ/Llama-3.1-GuideX-8B} \\
Qwen3-8B & \texttt{Qwen/Qwen3-8B} \\
\hline
GLiNER-large-v2.1 & \texttt{urchade/gliner\_large-v2.1} \\
GLiNER2-base & \texttt{fastino/gliner2-base-v1} \\
GLiNER2-large & \texttt{fastino/gliner2-large-v1} \\
GLiNER2.5-base & \texttt{fastino/gliner2.5-base-v1} \\
NuNER Zero-span & \texttt{numind/NuNER\_Zero-span} \\
ReDefiNER & \texttt{jungroo-ai/redefiner-0.8b} \\
\hline
\end{tabular}
\caption{Checkpoints on the Hugging Face Hub. Revisions are: GoLLIE-7B (\texttt{d3e41fe}), GuideX-8B (\texttt{a4f7364}), Qwen3-8B (\texttt{b968826}), ReDefiNER (\texttt{5a308e7}), GLiNER-large-v2.1 (\texttt{abd49a1}), GLiNER2-base (\texttt{f963421}), GLiNER2-large (\texttt{d7aa8a2}), GLiNER2.5-base (\texttt{07d99c0}), and NuNER Zero-span (\texttt{063b4de}).}
\label{app:tab:checkpoints}
\end{table}

\begin{figure*}[!t]
\scriptsize
\textbf{(a) GoLLIE-7B and GuideX-8B}
\begin{verbatim}
# The following lines describe the task definition
@dataclass
class Person(Entity):
    """Refers to an individual's name that is not a politician."""

    span: str  # Such as: "Bennelong", "Zappa", "Tower", "Andrea Fischer", "Wyden"

[...]
@dataclass
class Politician(Entity):
    """Refers to a person who is actively engaged in politics, holding a public office, involved in
    political activities or part of a political party. If a person entity is identified as a politician,
    annotate that person's name as a politician entity."""

    span: str  # Such as: "Bush", "Ronald Reagan", "Al Gore", "Joseph Stalin", "Richard Nixon"

[...]
# This is the text to analyze
text = 'They mostly engage in confronting the police during demonstrations and riots , [...]'

# The annotation instances that take place in the text above are listed here
result =
\end{verbatim}
\textbf{(b) Qwen3-8B}
\begin{verbatim}
Entity types:
- person: A "person" is a human individual, identified by name or title, such as "John Smith" (example)
  or "Mary Jones" (example).
[...]
- politician: A politician is a person involved in political activities, such as holding public office or
  influencing policy decisions (e.g., "President Biden" or "Prime Minister Trudeau").
[...]

Extract every mention of the entity types defined above from the text below.
Return only a JSON list with one object per mention, in the order in which the mentions appear in the
text. Copy each span exactly from the text. Write the two fields of each object in this order:
[{"type": "<entity type>", "span": "<text span>"}]
If the text has no mention of these types, return [].

Text: <sentence>
\end{verbatim}
\textbf{(c) GLiNER2 and GLiNER2.5 with guidelines}
\begin{verbatim}
( [P] entities [DESCRIPTION] person: Refers to an individual's name that is not a politician.
[DESCRIPTION] organization: [...] [DESCRIPTION] politician: Refers to a person who is actively engaged in
politics, [...] ( [E] person [E] organization [E] location [E] politician [E] political party
[E] election [E] event [E] country [E] other ) ) [SEP_TEXT] <sentence>
\end{verbatim}
\textbf{(d) ReDefiNER}
\begin{verbatim}
[RULES]
Extract every entity of the supplied types. Return exact spans from the query. Leave other text unlabelled.

[TYPE] Person
[DESCRIPTION] Refers to an individual's name that is not a politician.
PE1 Examples: "Bennelong", "Zappa", "Tower", "Andrea Fischer", "Wyden".

[...]
[TYPE] Politician
[DESCRIPTION] Refers to a person who is actively engaged in politics, holding a public office, involved in
political activities or part of a political party.
PO1 If a person entity is identified as a politician, annotate that person's name as a politician entity.
PO2 Examples: "Bush", "Ronald Reagan", "Al Gore", "Joseph Stalin", "Richard Nixon".
\end{verbatim}
\caption{Inputs for Politics in the original class order. With experiments with class names only, the input of (c) has no \texttt{[DESCRIPTION]} entries.}
\label{app:fig:prompts}
\end{figure*}

\paragraph{GoLLIE-7B and GuideX-8B.}
Both models receive the same prompts.
Each class is a Python dataclass whose docstring is the guideline released with GoLLIE~\cite{sainz2024gollie} for CrossNER.
Where the release has several definition sets for a class, we take the first with the first five examples.

\paragraph{Qwen3-8B.}
The prompt is a single user turn in the chat template of the model.
On CrossNER, the definitions are one sentence per class and were written by Qwen3-8B itself with greedy decoding, from a prompt that asks it not to mention other entity types.
On Few-NERD, Qwen3-8B reads the same guidelines and examples as the other two models (\S\ref{app:ssec:data}).

\paragraph{GLiNER models and NuNER Zero-span.}
These models receive the list of class names, written as lower-case words such as \texttt{political party}, in the given order.
For the three checkpoints of the GLiNER2 library, we also run a setting with guidelines, where those taken from GoLLIE's guideline for the class without its example mentions.
It places the descriptions before the list of names, both in the given order, so that the description and the name of a class move together.

\paragraph{ReDefiNER.}
The input is a rulebook with one section per class, which holds the class name, a description and numbered rule lines.
We use the rulebooks released with the model for CrossNER, which are built from GoLLIE's guidelines, and arrange their sections in our class orders.
The release also contains lines added to the sections of \texttt{Person} and of the specific class of each domain, but the experiments of the main text do not use these lines except where stated.

\subsection{Data}
\label{app:ssec:data}

\begin{table}[!t]
\centering
\footnotesize
\setlength{\tabcolsep}{3pt}
\begin{tabular}{@{}l rrr l rr@{}}
\hline
Domain & Sent. & $n$ & Ment. & $c_s$ & $|M_s|$ & $|M_g|$ \\
\hline
AI & 431 & 14 & 1,809 & \texttt{Researcher} & 160 & 67 \\
Literature & 416 & 12 & 2,266 & \texttt{Writer} & 567 & 175 \\
Music & 465 & 13 & 3,336 & \texttt{MusicalArtist} & 515 & 80 \\
Politics & 651 & 9 & 4,209 & \texttt{Politician} & 485 & 354 \\
Science & 543 & 17 & 3,089 & \texttt{Scientist} & 471 & 230 \\
\hline
\end{tabular}
\caption{Number of sentences (Sent.), classes ($n$), gold mentions (Ment.), the specific class ($c_s$), and gold mentions of the specific class ($|M_s|$) and of \texttt{Person} ($|M_g|$) in CrossNER test set.}
\label{app:tab:crossner-data}
\end{table}

\paragraph{CrossNER.}
We use the test sets of the five domains of CrossNER~\cite{liu2021crossner} (Table~\ref{app:tab:crossner-data}).
Each domain contains \texttt{Person} and one class for the people of the domain, and these two classes form the overlapping pair $(c_g, c_s)$ of the controlled swap experiments.

\paragraph{Few-NERD}
Few-NERD~\cite{ding-etal-2021-nerd} has 66 fine-grained types, all labeled manually.
We build a list of 18 classes from them (Table~\ref{app:tab:fewnerd-classes}).
Types that are specific cases of a general class, such as \texttt{person-politician}, are kept as classes of their own, and the remaining types are merged into the general class.
Mentions of the coarse type \texttt{other} have no class in the list and are removed from the reference.
This gives the overlapping pairs (\texttt{Person}, \texttt{Politician}) and (\texttt{Organization}, \texttt{Company}) that we use in the controlled swap experiments.
We draw 1,000 sentences from the test split, from 37,648 sentences.
Sentences are eligible if they have 5 to 80 tokens and do not occur in CrossNER, and only one copy of each text is kept.
In a fixed random order of remaining 36,654 sentences, we take first 250 sentences for each of \texttt{Politician}, \texttt{Athlete}, \texttt{Company}, and \texttt{Person}.
\texttt{Athlete} is not part of a pair we swap; its quota only adds mentions of a second specific class of people.
In result, the sample we used contains 3,324 mentions.
Few-NERD publishes no guidelines, so we wrote one sentence per class from the type names and their description in the dataset paper.
Because of the merged classes and the quotas, F1 on this sample is not comparable with published Few-NERD scores; we use it to compare class orders within a model.

\begin{table*}[!t]
\centering
\footnotesize
\setlength{\tabcolsep}{4pt}
\begin{tabular}{@{}lp{4.45cm}rp{7.05cm}@{}}
\hline
Class (ours) & Few-NERD types & Ment. & Guideline \\
\hline
\texttt{GeopoliticalEntity} & \texttt{location-GPE} & 545 & A country, state, province, city, town or other place with its own government. \\
\texttt{Location} & 6 other \texttt{location} types & 66 & A named geographic feature or area, such as a river, island, mountain, park, road or region. \\
\texttt{Actor} & \texttt{person-actor} & 38 & Someone who performs in films, television or theater. \\
\texttt{Artist} & \texttt{person-artist/author} & 43 & Someone who makes creative works, such as a painter, musician or author. \\
\texttt{Athlete} & \texttt{person-athlete} & 398 & Someone who competes in a sport. \\
\texttt{Director} & \texttt{person-director} & 17 & Someone who directs films, television or theater. \\
\texttt{Politician} & \texttt{person-politician} & 351 & Someone who holds or seeks public office, or is otherwise active in politics. \\
\texttt{Scholar} & \texttt{person-scholar} & 11 & Someone who does academic research, such as a mathematician, physicist, chemist, biologist or historian. \\
\texttt{Soldier} & \texttt{person-soldier} & 12 & Someone who serves in the armed forces. \\
\texttt{Person} & \texttt{person-other} & 533 & A human individual, identified by name. \\
\texttt{Company} & \texttt{organization-company} & 386 & A business that sells goods or services. \\
\texttt{PoliticalParty} & \texttt{organization-politicalparty} & 51 & A group that puts forward candidates for public office. \\
\texttt{SportsTeam} & \texttt{organization-sportsteam} & 137 & A club or national side that competes in a sport. \\
\texttt{Organization} & \texttt{organization-other} and 6 other \texttt{organization} types & 267 & A named group of people with a shared purpose, such as an agency, school, newspaper, religious group, band or league. \\
\texttt{Building} & all \texttt{building} types & 86 & A named structure, such as an airport, hospital, hotel, library, restaurant, stadium or theater. \\
\texttt{Art} & all \texttt{art} types & 102 & A named creative work, such as a film, song, book, painting or broadcast program. \\
\texttt{Product} & all \texttt{product} types & 167 & A named item that is made or sold, such as a vehicle, weapon, food, game or piece of software. \\
\texttt{Event} & all \texttt{event} types & 114 & A named happening, such as a war, disaster, election, protest or sports competition. \\
\hline
\end{tabular}
\caption{The 18 classes of the Few-NERD sample in their original order in the paper, with the Few-NERD types they hold, the number of mentions in the sample, and the guideline we wrote for each class.}
\label{app:tab:fewnerd-classes}
\end{table*}

\subsection{Class orders}
\label{app:orders}

The six random orders of a dataset are permutations of its original order.
They are drawn with a pseudo-random generator that is seeded from a fixed seed (\texttt{20261021}) together with the original order.
Each dataset thus has its own 8 orders, all models use the same 8 on a dataset.
Table~\ref{app:tab:orders} lists the original order of each dataset and, as an example, the 8 orders of Politics.
In the original order of Few-NERD, the coarse types follow the order of the dataset paper, and within a coarse type the general class comes after its specific classes.

\begin{table*}[!t]
\centering
\footnotesize
\setlength{\tabcolsep}{4pt}
\begin{tabular}{@{}lp{13.3cm}@{}}
\hline
\multicolumn{2}{@{}l}{\textit{Original class orders}} \\
\hline
AI & Field, Task, Product, Algorithm, Researcher, Metric, University, Country, Person, Organization, Location, ProgrammingLanguage, Conference, Other \\
Literature & Book, Writer, Award, Poem, Event, Magazine, LiteraryGenre, Person, Location, Organization, Country, Other \\
Music & MusicGenre, Song, Band, Album, MusicalArtist, MusicalInstrument, Award, Event, Country, Location, Organization, Person, Other \\
Politics & Person, Organization, Location, Politician, PoliticalParty, Election, Event, Country, Other \\
Science & Scientist, Person, University, Organization, Country, Location, Discipline, Enzyme, Protein, ChemicalElement, ChemicalCompound, AstronomicalObject, AcademicJournal, Event, Theory, Award, Other \\
Few-NERD & GeopoliticalEntity, Location, Actor, Artist, Athlete, Director, Politician, Scholar, Soldier, Person, Company, PoliticalParty, SportsTeam, Organization, Building, Art, Product, Event \\
\hline
\multicolumn{2}{@{}l}{\textit{8 orders used in Politics}} \\
\hline
Original & Person, Organization, Location, Politician, PoliticalParty, Election, Event, Country, Other \\
Reverse & Other, Country, Event, Election, PoliticalParty, Politician, Location, Organization, Person \\
Random 1 & Location, Election, Politician, PoliticalParty, Person, Organization, Event, Country, Other \\
Random 2 & PoliticalParty, Organization, Country, Other, Location, Politician, Person, Event, Election \\
Random 3 & Politician, Election, Event, Country, Organization, Location, Person, Other, PoliticalParty \\
Random 4 & Election, Person, Organization, Location, Politician, PoliticalParty, Country, Event, Other \\
Random 5 & Organization, Location, Country, Politician, PoliticalParty, Event, Person, Election, Other \\
Random 6 & Event, Other, PoliticalParty, Organization, Election, Person, Location, Country, Politician \\
\hline
\end{tabular}
\caption{Class orders.}
\label{app:tab:orders}
\end{table*}

\subsection{Inference}
\label{app:ssec:inference}

\paragraph{Generation-based models.}
GoLLIE-7B and GuideX-8B receive the prompt as plain text without a chat template and decode greedily, one sentence at a time and without a repetition penalty.
Prompt and output together may take 2,048 tokens; the exception is GoLLIE-7B in Music, with at most 512 new tokens.
Qwen3-8B decodes greedily with at most 1,024 new tokens, with the thinking mode turned off.

\paragraph{Span scoring models.}
The span scoring models run with the default settings of their libraries.
All keep the spans whose score exceeds 0.5.
ReDefiNER reads windows of 256 tokens and scores spans of at most 16 tokens.
GLiNER-large-v2.1, NuNER Zero-span, and ReDefiNER return at most one class per span.
GLiNER2 and GLiNER2.5 can return several classes for one span, and each is scored as a separate prediction.

\paragraph{Failed outputs.}
Table~\ref{app:tab:failed} counts the outputs of the generation-based models that yield no prediction over the 8 class orders.
For Qwen3-8B, 847 of the 1,000 failed outputs name a class that is not in the list, 131 reach the length limit, and 22 cannot be parsed.
The span scoring models generate no text and have no such failures.

\begin{table}[!t]
\centering
\footnotesize
\setlength{\tabcolsep}{2pt}
\begin{tabular}{@{}l rrrrr r@{}}
\hline
Model & AI & Lit. & Music & Pol. & Sci. & All (\%) \\
\hline
GoLLIE-7B & 0 & 8 & 19 & 1 & 14 & 42 (0.2) \\
GuideX-8B & 3 & 0 & 2 & 0 & 0 & 5 (0.0) \\
Qwen3-8B & 176 & 208 & 223 & 135 & 258 & 1,000 (5.0) \\
\hline
Outputs & 3,448 & 3,328 & 3,720 & 5,208 & 4,344 & 20,048 \\
\hline
\end{tabular}
\caption{Outputs that yield no prediction, over the 8 class orders of each CrossNER domain.}
\label{app:tab:failed}
\end{table}

\paragraph{Scoring and intervals.}
A predicted mention is assumed to match a reference mention of the same sentence, if both have the same class and the same text after lowercasing.
The confusion rate $\rho$ compares character offsets for the span scoring models and span text for the generation-based models.
Spans are compared by text for the generation-based models  and by character offsets for the span scoring models.
All intervals mentioned in the main text are 95\% intervals from a paired bootstrap with 2,000 draws.
Each draw resamples the test sentences with replacement, and is applied to every order of a model, so that orders are always compared on the same sentences.
This gives an approximate simultaneous interval for all pairs of the 8 orders.
For an order gap $g$, each draw gives the error $e_k$ of the F1 of order $k$ against its observed value, and $b$ is the 95th percentile of $\max_k e_k - \min_k e_k$ over the draws.
The interval is $[\max(0, g - b),\, g + b]$, so its lower bound is $0$ whenever the gap is not larger than $b$.

\section{Order Gaps: Additional Results}
\label{app:sec:gaps}

\subsection{CrossNER}
\label{app:ssec:crossner}

\begin{table*}[!t]
\centering
\small
\renewcommand{\arraystretch}{1.15}
\begin{tabular}{l rr rr rr rr rr}
\hline
 & \multicolumn{2}{c}{AI} & \multicolumn{2}{c}{Literature} & \multicolumn{2}{c}{Music} & \multicolumn{2}{c}{Politics} & \multicolumn{2}{c}{Science} \\
\cline{2-11}
Model & Max & Min & Max & Min & Max & Min & Max & Min & Max & Min \\
\hline
GoLLIE-7B & 58.80 & 55.17 & 67.52 & 61.89 & 70.12 & 61.15 & 59.51 & 53.09 & 59.86 & 52.26 \\
GuideX-8B & 69.01 & 65.34 & 66.83 & 65.19 & 77.83 & 70.95 & 78.31 & 71.58 & 68.49 & 64.59 \\
Qwen3-8B & 43.35 & 39.45 & 46.69 & 40.44 & 63.22 & 55.31 & 53.64 & 48.04 & 52.72 & 45.21 \\
\hline
GLiNER-large-v2.1 & 52.94 & 52.08 & 58.76 & 57.41 & 72.45 & 71.35 & 64.82 & 63.57 & 61.47 & 60.37 \\
GLiNER2-base & 48.78 & 47.89 & 52.14 & 51.22 & 63.12 & 62.11 & 63.90 & 62.75 & 51.01 & 49.82 \\
\quad + guidelines & 57.17 & 48.49 & 56.00 & 55.63 & 64.22 & 63.29 & 63.53 & 62.76 & 58.36 & 55.13 \\
GLiNER2-large & 50.17 & 49.39 & 56.48 & 54.64 & 64.08 & 63.00 & 66.47 & 65.75 & 53.65 & 52.16 \\
\quad + guidelines & 58.70 & 56.88 & 60.29 & 57.40 & 64.41 & 61.62 & 65.46 & 63.97 & 57.23 & 55.74 \\
GLiNER2.5-base & 53.92 & 49.86 & 58.90 & 48.60 & 66.64 & 57.12 & 63.88 & 54.61 & 59.81 & 50.48 \\
\quad + guidelines & 53.76 & 52.51 & 57.84 & 53.55 & 65.62 & 61.35 & 61.72 & 58.86 & 60.67 & 54.80 \\
NuNER Zero-span & 61.38 & 60.02 & 65.49 & 63.99 & 75.83 & 74.98 & 73.47 & 72.18 & 67.22 & 65.72 \\
ReDefiNER & 68.76 & 66.21 & 71.42 & 68.26 & 76.87 & 74.48 & 79.70 & 77.51 & 67.34 & 63.10 \\
\hline
\end{tabular}
\caption{Highest (Max) and lowest (Min) F1 over the 8 class orders on CrossNER. Note that the order gaps of Table~\ref{tab:order-gaps} are computed before rounding, so they can differ by $0.01$ from Max $-$ Min of the values shown here.}
\label{app:tab:f1-range}
\end{table*}

\begin{table}[!t]
\centering
\footnotesize
\setlength{\tabcolsep}{3pt}
\begin{tabular}{@{}l rrrrr@{}}
\hline
Model & AI & Lit. & Music & Pol. & Sci. \\
\hline
GoLLIE-7B & \textbf{5.52} & 0.85 & 1.59 & 1.20 & 1.69 \\
GuideX-8B & 1.69 & 1.40 & 1.46 & 0.88 & 1.46 \\
Qwen3-8B & 4.02 & 3.20 & 2.13 & 4.54 & 2.34 \\
\hline
GLiNER-large-v2.1 & 1.36 & 0.52 & 0.33 & 1.30 & 0.81 \\
GLiNER2-base & 0.61 & 0.54 & 0.39 & 0.45 & 0.63 \\
\quad + guidelines & \textbf{12.24} & 0.43 & 0.33 & 0.32 & 0.68 \\
GLiNER2-large & 0.57 & 0.91 & 0.41 & 0.49 & 0.71 \\
\quad + guidelines & 1.05 & 0.54 & 1.38 & 0.78 & 1.18 \\
GLiNER2.5-base & 1.19 & 1.11 & 1.14 & 1.72 & 2.14 \\
\quad + guidelines & 0.44 & 0.98 & 0.97 & 0.76 & 1.12 \\
NuNER Zero-span & 0.86 & 1.11 & 0.49 & 0.69 & 0.97 \\
ReDefiNER & 1.41 & 0.84 & 0.64 & 0.97 & 0.82 \\
\hline
\end{tabular}
\caption{Order gap in F1 on CrossNER when the class is ignored, so that a mention is correct if its span matches. For GLiNER2 and GLiNER2.5, a span returned with several classes is counted as one prediction. Bold marks values of 5 points or more.}
\label{app:tab:class-ignored}
\end{table}

\begin{figure*}[!t]
\centering
\includegraphics[width=\textwidth]{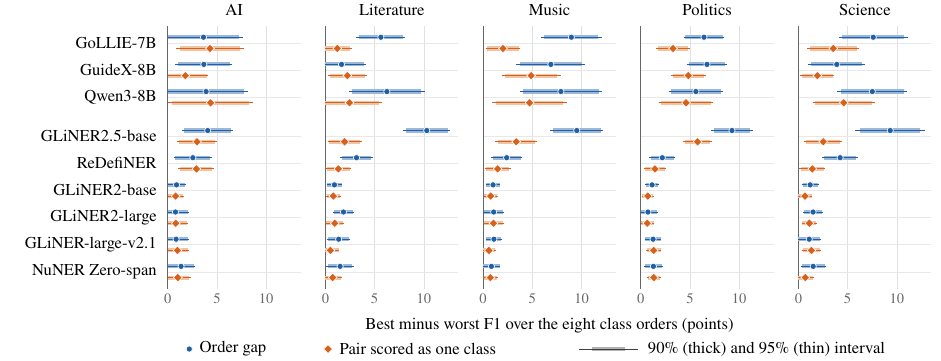}
\caption{Order gap on CrossNER in F1 points (circles), and the gap when \texttt{Person} and the domain's specific class are scored as one class (diamonds), with 90\% (thick) and 95\% (thin) intervals.}
\label{app:fig:gap-intervals}
\end{figure*}

Table~\ref{app:tab:f1-range} supplements the results in Table~\ref{tab:order-gaps} providing the highest and lowest F1 scores for each experiment, and Table~\ref{app:tab:class-ignored} shows the order gaps recomputed with the class ignored, so that a mention is correct if its span matches.
Figure~\ref{app:fig:gap-intervals} shows the order gaps of Table~\ref{tab:order-gaps} with their intervals.
The 95\% interval excludes zero for 35 of the 45 gaps.

\subsection{Few-NERD}
\label{app:ssec:fewnerd-gaps}

On the Few-NERD sample (Table~\ref{app:tab:fewnerd}), Qwen3-8B has an order gap of $10.2$ F1, larger than in any CrossNER domain.
The gaps of GoLLIE-7B and GuideX-8B are $2.8$ and $1.7$ points.
Scoring one of the two overlapping pairs as one class does not reduce the gap of Qwen3-8B: it stays at $9.6$ for (\texttt{Person}, \texttt{Politician}) and at $10.1$ for (\texttt{Organization}, \texttt{Company}), whereas on CrossNER the same processing lowers the gap in four of the five domains (Figure~\ref{app:fig:gap-intervals}).

\begin{table}[!t]
\centering
\footnotesize
\setlength{\tabcolsep}{2.5pt}
\begin{tabular}{@{}llrc@{}}
\hline
Model & Scored as & Gap & 95\% interval \\
\hline
GoLLIE-7B & all classes & 2.79 & [0.42, 5.17] \\
 & \texttt{Person}+\texttt{Politician} & 3.10 & [0.75, 5.44] \\
 & \texttt{Organization}+\texttt{Company} & 2.31 & [0.09, 4.54] \\
\hline
GuideX-8B & all classes & 1.72 & [0.00, 3.48] \\
 & \texttt{Person}+\texttt{Politician} & 0.96 & [0.00, 2.62] \\
 & \texttt{Organization}+\texttt{Company} & 2.07 & [0.37, 3.77] \\
\hline
Qwen3-8B & all classes & 10.18 & [7.12, 13.24] \\
 & \texttt{Person}+\texttt{Politician} & 9.59 & [6.53, 12.65] \\
 & \texttt{Organization}+\texttt{Company} & 10.14 & [7.18, 13.10] \\
\hline
\end{tabular}
\caption{Order gap in F1 points on the Few-NERD sample: with all classes scored and with one overlapping pair scored as one class.}
\label{app:tab:fewnerd}
\end{table}

\subsection{Paraphrasing the instruction}
\label{app:ssec:paraphrasing}

For the comparison of \S\ref{ssec:order-gaps}, we wrote 7 paraphrases of the instruction for Qwen3-8B (Figure~\ref{app:fig:prompts}).
A rewording changes the instruction only: the class list in its original order, the definitions and the output format stay the same.
The first sentences of the 7 paraphrases are:
\begin{itemize}
\setlength{\itemsep}{0pt}
\setlength{\parskip}{0pt}
\small
\item Find all mentions of the entity types listed above in the following text.
\item Your task is named entity recognition with the entity types above.
\item Identify every entity in the text below that belongs to one of the types defined above.
\item Using the definitions above, annotate the text below.
\item Which mentions in the text below belong to the entity types above?
\item Label the text below with the entity types above.
\item Go through the text below and extract all entities of the types described above.
\end{itemize}

\begin{table}[!t]
\centering
\footnotesize
\setlength{\tabcolsep}{3pt}
\begin{tabular}{@{}l rrc rr@{}}
\hline
 & \multicolumn{3}{c}{F1} & \multicolumn{2}{c}{$\rho$} \\
\cline{2-6}
Domain & Ord. & Word. & Ord.\ $-$ Word.\ [95\%] & Ord. & Word. \\
\hline
AI & $3.90$ & $5.99$ & $-2.09$ [$-4.81$, $1.89$] & $9.4$ & $5.6$ \\
Literature & $6.25$ & $7.77$ & $-1.52$ [$-3.39$, $1.85$] & $27.0$ & $10.1$ \\
Music & $7.91$ & $5.85$ & $2.06$ [$-0.45$, $5.80$] & $42.5$ & $10.1$ \\
Politics & $5.60$ & $2.75$ & $2.85$ [$0.85$, $4.88$] & $24.7$ & $3.1$ \\
Science & $7.50$ & $6.33$ & $1.17$ [$-1.30$, $3.72$] & $22.9$ & $10.6$ \\
\hline
\end{tabular}
\caption{Qwen3-8B on CrossNER: gap over the 8 class orders (Ord.) and over the 8 wordings of the instruction (Word.).}
\label{app:tab:paraphrases}
\end{table}

Table~\ref{app:tab:paraphrases} compares the 8 wordings, the original and the seven rewordings, with the 8 class orders.
The F1 gap over orders exceeds the gap over wordings with an interval that excludes zero in Politics only.
The reworded prompts also fail more often: 3.6\% to 10.7\% of their outputs per domain yield no prediction, against 2.6\% to 6.3\% over the class orders, so part of the gap over wordings may come from failed outputs.

\section{Label Changes}
\label{app:sec:label-changes}

For each of the $\binom{8}{2}=28$ pairs of class orders, a mention returned under at least one of the two orders falls into one of three cases:
\begin{enumerate}
\setlength{\itemsep}{0pt}
\setlength{\parskip}{0pt}
\item \textit{Label change}: two classes differ; these are the changes of Table~\ref{tab:label-changes}.
\item \textit{Returned under one order only}: if the other order does not return it at all.
\item \textit{Several classes}: the classes they give it differ, and at least one of the two orders gives it more than one class, for example \texttt{Person} under one order and both \texttt{Person} and \texttt{Politician} under the other.
Such a change cannot be assigned to one pair of classes, so we do not count it as a label change.
\end{enumerate}
The numbers in Table~\ref{tab:label-changes} are from label changes whose two classes form an overlapping pair, divided by the number of all label changes of the domain.
Table~\ref{app:tab:label-change-details} contains statistics for the three above cases.

\begin{table}[!t]
\centering
\footnotesize
\setlength{\tabcolsep}{3pt}
\begin{tabular}{@{}l rrr@{}}
\hline
Model & Label & One order & Several \\
\hline
GoLLIE-7B & 26,824 & 25,595 & 113 \\
GuideX-8B & 21,860 & 26,558 & 80 \\
Qwen3-8B & 34,093 & 100,427 & 2,346 \\
\hline
GLiNER-large-v2.1 & 6,923 & 18,238 & 140 \\
GLiNER2-base & 1,246 & 17,926 & 16,756 \\
GLiNER2-large & 3,009 & 19,820 & 13,267 \\
GLiNER2.5-base & 22,384 & 41,212 & 41,440 \\
NuNER Zero-span & 4,784 & 15,477 & 121 \\
ReDefiNER & 19,193 & 14,897 & 551 \\
\hline
\end{tabular}
\caption{Changes between class orders on CrossNER, summed over the 28 pairs of orders and the five domains: mentions returned by both orders with a single class that differs (Label; the changes of Table~\ref{tab:label-changes}), mentions returned by one of the two orders only (One order), and mentions with different sets of classes of which at least one holds several classes (Several).}
\label{app:tab:label-change-details}
\end{table}

\section{Controlled Swap: Additional Results}
\label{app:sec:swap}

\begin{table}[!t]
\centering
\footnotesize
\setlength{\tabcolsep}{3pt}
\begin{tabular}{@{}l rr c@{}}
\hline
Dataset & Ovl. & Unr. & Difference [95\%] \\
\hline
\multicolumn{4}{@{}l}{\textit{GoLLIE-7B}} \\
Politics & $15.8$ & $0.8$ & $15.1$ [$11.9$, $17.6$] \\
Science & $23.7$ & $9.3$ & $14.4$ [$8.9$, $19.9$] \\
Few-NERD, \texttt{Politician} & $4.6$ & $0.9$ & $3.8$ [$1.5$, $5.8$] \\
Few-NERD, \texttt{Company} & $8.0$ & $4.6$ & $3.4$ [$0.5$, $6.1$] \\
\hline
\multicolumn{4}{@{}l}{\textit{GuideX-8B}} \\
Politics & $6.4$ & $3.5$ & $2.9$ [$1.0$, $5.7$] \\
Science & $8.7$ & $10.2$ & $-1.6$ [$-6.3$, $3.5$] \\
Few-NERD, \texttt{Politician} & $8.2$ & $0.8$ & $7.4$ [$4.5$, $9.4$] \\
Few-NERD, \texttt{Company} & $8.0$ & $3.0$ & $5.1$ [$3.1$, $7.4$] \\
\hline
\end{tabular}
\caption{Mean absolute swap effect $\frac{1}{4}\sum_{p \in P}|\Delta_p|$ in percentage points when the overlapping pair is exchanged (Ovl.) and when two unrelated classes are exchanged (Unr.), and their difference. The unrelated classes (used as $c_s$) are \texttt{Country} and \texttt{Election} in Politics, \texttt{Country} and \texttt{Award} in Science, and \texttt{Product} and \texttt{Event} on Few-NERD.}
\label{app:tab:control}
\end{table}

Table~\ref{app:tab:controlled-swap-all} presents the swap effect $\Delta_p$ at each placement for the five models of \S\ref{ssec:controlled-swap} on all datasets on which they were run.

\subsection{Few-NERD}
\label{app:ssec:fewnerd-swap}
On Few-NERD, the three generation-based models keep the interpretation they have in Politics and Science.
For Qwen3-8B, $\bar{\Delta}$ is $19.2$ points for (\texttt{Person}, \texttt{Politician}) and $27.5$ for (\texttt{Organization}, \texttt{Company}), and $\Delta_p$ is again positive at all four placements.
For GuideX-8B, $\bar{\Delta}$ is $6.3$ and $7.8$ points.
For GoLLIE-7B it is $-4.6$ points for (\texttt{Person}, \texttt{Politician}), and at $p = (1, n)$ the model again favors the class that closes the list, by $10$ and $11$ points for the two pairs.
For (\texttt{Organization}, \texttt{Company}), the interval of its $\bar{\Delta}$ includes zero, but every placement shows an effect: $\Delta_p$ is $-4$ and $-11$ points at $(1, 2)$ and $(1, n)$, and $9$ and $8$ points at the other two placements, each with an interval that excludes zero.

\begin{table*}[!t]
\centering
\scriptsize
\begin{tabular}{lll c rrrr}
\hline
\rule{0pt}{2.5ex}
Model & Dataset & $c_s$ & $\bar{\Delta}$ [95\% interval] & $(1,2)$ & $(\lfloor n/2 \rfloor, \lfloor n/2 \rfloor + 1)$ & $(n-1,n)$ & $(1,n)$ \\
\hline
GoLLIE-7B & Politics & \texttt{Politician} & $-$13.9 [$-$16.7, $-$11.2] & $-$14.2 & 3.9 & $-$6.6 & $-$38.6 \\
 & Science & \texttt{Scientist} & $-$6.4 [$-$11.8, $-$1.5] & $-$21.4 & 12.7 & 21.9 & $-$38.6 \\
 & Few-NERD & \texttt{Politician} & $-$4.6 [$-$6.8, $-$2.7] & $-$0.6 & $-$4.0 & $-$4.0 & $-$10.0 \\
 & Few-NERD & \texttt{Company} & 0.5 [$-$2.0, 3.5] & $-$4.4 & 9.1 & 8.0 & $-$10.6 \\
\hline
GuideX-8B & Politics & \texttt{Politician} & 4.2 [1.5, 6.8] & 3.9 & $-$4.3 & $-$0.2 & 17.3 \\
 & Science & \texttt{Scientist} & 4.6 [1.2, 8.6] & $-$5.1 & $-$3.0 & 17.4 & 9.1 \\
 & Few-NERD & \texttt{Politician} & 6.3 [3.9, 8.7] & 6.6 & $-$3.7 & 6.8 & 15.7 \\
 & Few-NERD & \texttt{Company} & 7.8 [5.4, 10.4] & 3.9 & 7.5 & 20.2 & $-$0.5 \\
\hline
Qwen3-8B & Politics & \texttt{Politician} & 14.7 [11.2, 18.4] & 23.9 & 5.4 & 12.4 & 17.1 \\
 & Science & \texttt{Scientist} & 14.2 [10.2, 18.7] & 22.7 & 0.6 & 3.8 & 29.5 \\
 & Few-NERD & \texttt{Politician} & 19.2 [15.8, 22.5] & 21.7 & 3.1 & 11.7 & 40.2 \\
 & Few-NERD & \texttt{Company} & 27.5 [23.2, 32.1] & 32.1 & 15.3 & 20.2 & 42.5 \\
\hline
GLiNER2.5-base & AI & \texttt{Researcher} & 17.7 [14.0, 21.3] & 6.9 & 19.4 & $-$30.6 & 75.0 \\
 & Literature & \texttt{Writer} & 20.4 [18.1, 22.9] & 13.1 & 7.8 & $-$5.8 & 66.7 \\
 & Music & \texttt{MusicalArtist} & 20.2 [17.7, 22.6] & 7.0 & 8.5 & $-$4.5 & 69.7 \\
 & Politics & \texttt{Politician} & 23.2 [20.6, 25.4] & 9.5 & 18.4 & $-$18.1 & 83.1 \\
 & Science & \texttt{Scientist} & 30.2 [26.5, 33.4] & 14.0 & 39.1 & $-$20.0 & 87.7 \\
\hline
\quad + guidelines & AI & \texttt{Researcher} & 3.8 [1.3, 6.2] & 2.5 & 0.6 & $-$5.0 & 16.9 \\
 & Literature & \texttt{Writer} & 13.1 [10.6, 16.0] & 11.1 & 6.7 & $-$9.2 & 43.9 \\
 & Music & \texttt{MusicalArtist} & 6.2 [4.8, 7.8] & 3.9 & 1.7 & $-$1.6 & 20.6 \\
 & Politics & \texttt{Politician} & 5.7 [3.9, 7.9] & 0.2 & 2.5 & $-$6.2 & 26.4 \\
 & Science & \texttt{Scientist} & 14.3 [11.2, 17.0] & 7.4 & 3.8 & $-$8.1 & 53.9 \\
\hline
ReDefiNER & AI & \texttt{Researcher} & $-$4.4 [$-$7.1, $-$2.0] & 1.9 & $-$1.2 & $-$4.4 & $-$13.8 \\
 & Literature & \texttt{Writer} & $-$0.8 [$-$2.0, 0.5] & 0.9 & 4.2 & 5.6 & $-$13.9 \\
 & Music & \texttt{MusicalArtist} & $-$5.6 [$-$7.3, $-$3.9] & 2.1 & 2.9 & 4.5 & $-$32.0 \\
 & Politics & \texttt{Politician} & $-$0.7 [$-$2.2, 1.0] & 10.7 & 1.2 & 1.2 & $-$15.9 \\
 & Science & \texttt{Scientist} & $-$3.7 [$-$5.6, $-$1.9] & 8.3 & $-$4.2 & 2.3 & $-$21.2 \\
\hline
\end{tabular}
\caption{Swap effect $\Delta_p$ at each placement and its mean $\bar{\Delta}$, in percentage points. $c_g$ is \texttt{Person} except when $c_s$ is \texttt{Company}, where $c_g$ is \texttt{Organization} for the case.}
\label{app:tab:controlled-swap-all}
\end{table*}

\subsection{Non-overlapping pairs}
\label{app:control}

To test whether the effect is particular to overlapping pairs, we apply the same four placements to two unrelated classes, with $c_g$ and $c_s$ kept in their original relative order, and measure the change $\Delta^{\mathrm{u}}_p$ of the same confusion rate $\rho$ when the two unrelated classes are exchanged.
The sign of $\Delta^{\mathrm{u}}_p$ has no meaning, so we compare the mean absolute effects $\frac{1}{4}\sum_{p \in P} |\Delta_p|$ and $\frac{1}{4}\sum_{p \in P} |\Delta^{\mathrm{u}}_p|$.
Table~\ref{app:tab:control} summarizes the results.

On Few-NERD, the mean absolute effect of exchanging \texttt{Product} and \texttt{Event} is at most $4.6$ points, and that of the overlapping pair is larger in all six cases, by $3.4$ to $23.1$ points.
On CrossNER, the difference is $15.1$ and $14.4$ points for GoLLIE-7B in Politics and Science, and $2.9$ points for GuideX-8B in Politics; for GuideX-8B in Science it is $-1.6$ points with an interval that includes zero.
In total, the interval of the difference excludes zero in 9 of 10 cases.

\begin{table*}[!t]
\centering
\scriptsize
\setlength{\tabcolsep}{5pt}
\begin{tabular}{@{}l rrr c rrrr r@{}}
\hline
\rule{0pt}{2.5ex}
Prompt & $\bar{\rho}$ & $\bar{\rho}_{g \to s}$ & F1 & $\bar{\Delta}$ [95\% interval] & $(1,2)$ & $(\lfloor n/2 \rfloor, \lfloor n/2 \rfloor + 1)$ & $(n-1,n)$ & $(1,n)$ & Failed \\
\hline
\multicolumn{10}{@{}l}{\textit{Politics}} \\
Unmodified & $55.2$ & $0.3$ & $50.7$ & $14.7$ [$11.2$, $18.4$] & $23.9$ & $5.4$ & $12.4$ & $17.1$ & $2.9$ \\
Precedence & $21.3$ & $3.9$ & $53.0$ & $24.9$ [$20.4$, $29.6$] & $21.2$ & $16.7$ & $30.7$ & $30.9$ & $1.8$ \\
General instruction & $56.9$ & $0.2$ & $51.0$ & $12.7$ [$9.1$, $16.4$] & $17.9$ & $9.7$ & $12.2$ & $11.1$ & $2.5$ \\
Residual name & $14.4$ & $1.1$ & $52.2$ & $12.2$ [$9.4$, $15.0$] & $6.2$ & $-2.9$ & $18.1$ & $27.2$ & $10.3$ \\
\hline
\multicolumn{10}{@{}l}{\textit{Science}} \\
Unmodified & $78.7$ & $0.3$ & $48.1$ & $14.2$ [$10.2$, $18.7$] & $22.7$ & $0.6^{\dagger}$ & $3.8$ & $29.5$ & $5.8$ \\
Precedence & $42.9$ & $1.6$ & $52.5$ & $37.7$ [$32.4$, $43.1$] & $22.3$ & $16.3$ & $38.6$ & $73.5$ & $5.0$ \\
General instruction & $80.0$ & $0.1$ & $47.6$ & $12.7$ [$9.1$, $17.0$] & $15.9$ & $2.8^{\dagger}$ & $5.7$ & $26.3$ & $7.4$ \\
Residual name & $31.3$ & $1.1$ & $50.7$ & $27.1$ [$22.8$, $31.3$] & $18.5$ & $3.8^{\dagger}$ & $17.0$ & $69.2$ & $12.3$ \\
\hline
\end{tabular}
\caption{Prompt modifications for Qwen3-8B. $\bar{\rho}$, $\bar{\rho}_{g \to s}$ (both in \%) and F1 are means over the 8 orders of the controlled swap; $\bar{\Delta}$ and $\Delta_p$ at the four placements are in percentage points, and $\dagger$ marks a $\Delta_p$ whose 95\% interval includes zero. Failed is the percentage of outputs that yield no prediction.}
\label{app:tab:prompt-mods}
\end{table*}

\section{Countermeasures: Details}
\label{app:countermeasures}

\subsection{Set-Based Prompting and RoToR}
\label{app:attention}

\paragraph{Set-Based Prompting.}
Following \citet{mcilroyyoung2024orderindependencefinetuning}, every segment starts at the same position after the shared prefix, and tokens of different segments do not attend to each other.
The tokens after the list attend to all segments and continue from the position after the longest one.
Recall falls from $51.6$ to $17.8$ in Politics and from $44.6$ to $17.4$ in Science, and no mention of $c_s$ is labeled correctly.
The confusion rate falls as well, to $30.3\%$ and $58.8\%$, since the model returns far fewer mentions.

\paragraph{RoToR.}
Following \citet{yoon-etal-2025-rotor}, the segments are arranged in one global order.
Each segment attends to all others in the rotation of the global order that ends with the segment itself, and the tokens after the list read the segments in the global order.
We implement this attention and the default global order, the lexicographic order of the token IDs of the segments, and we do not use Selective Routing.
With each of the 8 class orders in turn as the global order, the order gap of Qwen3-8B falls from $5.6$ to $3.9$ F1 points in Politics, a change of $-1.7$ [$-3.6$, $0.1$], and from $7.5$ to $3.4$ in Science, a change of $-4.2$ [$-6.9$, $-0.9$].
With the 8 orders of the controlled swap as the global order, $\Delta_p$ at the four placements $(1, 2)$, middle, $(n-1, n)$ and $(1, n)$ is $13.4$, $2.1$, $6.2$ and $4.5$ points in Politics and $3.8$, $-0.6$, $4.9$ and $4.7$ in Science; intervals were computed for $\bar{\Delta}$ only.

\subsection{Prompt modifications}
\label{app:prompt-mods}

The three modifications change the prompt of Figure~\ref{app:fig:prompts} as follows.
The \textit{precedence} adds the sentence ``Annotate a politician as "politician", not as "person".'' after the first sentence of the instruction; in Science it names `scientist' instead of `politician'.
The \textit{residual name} changes the name of the general class in the class list from \texttt{person} to \texttt{other person} and leaves its definition as it is.
The \textit{general instruction} adds ``If an entity fits more than one type, annotate it with the most specific type only.'' at the same place.

Table~\ref{app:tab:prompt-mods} gives the results by placement.
The values without modification are means over the 8 orders of the controlled swap, and therefore differ from the means over the 8 class orders, for which $\bar{\rho}$ is $57.1\%$ in Politics and $72.7\%$ in Science.
With the precedence rule, $\Delta_p$ stays positive at every placement and grows at all but $(1, 2)$, up to $73.5$ points at $(1, n)$ in Science.
The rule lowers the confusion rate most where $c_s$ is listed first: in Science, $\rho$ falls from $71.7\%$ to $24.0\%$ on average over the four orders with $c_s$ first, and from $85.8\%$ to $61.7\%$ over the four with $c_g$ first.
The residual name behaves in the same way in Science, while in Politics its $\bar{\Delta}$ is close to the value without modification, with $\Delta_p$ smaller at $(1, 2)$ and larger at $(1, n)$.
No modification lowers the size of $\bar{\Delta}$ with an interval that excludes zero: the change is $-2.5$ [$-7.3$, $2.2$] and $13.0$ [$5.3$, $19.9$] points for the residual name in Politics and Science, $-2.0$ [$-4.8$, $0.8$] and $-1.5$ [$-4.7$, $1.3$] for the general instruction, and $10.2$ [$4.3$, $16.3$] and $23.5$ [$15.7$, $30.5$] for the precedence rule.
F1 rises with the two modifications that lower the confusion rate, by $2.3$ and $4.4$ points for the precedence rule and by $1.5$ and $2.6$ for the residual name, with intervals that exclude zero.

\end{document}